\documentclass[11pt]{videococo}

\usepackage{graphicx,tabularx,array,booktabs,amsmath,amssymb,tikz,caption}
\usetikzlibrary{calc,arrows.meta,positioning,fit,backgrounds}

\definecolor{Ink}{HTML}{193430}
\definecolor{Coast}{HTML}{28453F}
\definecolor{Muted}{HTML}{587069}
\definecolor{RefBlue}{HTML}{2A4E6E}
\definecolor{TableRule}{HTML}{8EA199}
\definecolor{LightRule}{HTML}{D0DDD6}
\definecolor{NeutralTint}{HTML}{F7F5EE}
\definecolor{PanelTint}{HTML}{EBF3EE}
\definecolor{IvoryFill}{HTML}{FFFDF8}
\definecolor{TreeLine}{HTML}{4F645D}
\definecolor{TrunkInk}{HTML}{28453F}

\definecolor{SlateBlue}{HTML}{3B678E}
\definecolor{SlateTint}{HTML}{F0F5F9}
\definecolor{SlateBranch}{HTML}{789CBD}
\definecolor{SteelIndigo}{HTML}{6E4C7A}
\definecolor{IndigoTint}{HTML}{F4EEF6}
\definecolor{IndigoBranch}{HTML}{9F82AA}
\definecolor{DeepTeal}{HTML}{25675A}
\definecolor{TealTint}{HTML}{EBF3EE}
\definecolor{TealBranch}{HTML}{6FA69A}
\definecolor{SageGreen}{HTML}{4E7A4B}
\definecolor{SageTint}{HTML}{F1F6EF}
\definecolor{SageBranch}{HTML}{84AB80}
\definecolor{WarmOchre}{HTML}{B67D1E}
\definecolor{OchreTint}{HTML}{FBF4E4}
\definecolor{OchreBranch}{HTML}{D2A556}
\definecolor{RustSienna}{HTML}{C94B24}
\definecolor{SiennaTint}{HTML}{FAF0EB}
\definecolor{SiennaBranch}{HTML}{DC866B}
\definecolor{MutedPlum}{HTML}{8D4B6A}
\definecolor{PlumTint}{HTML}{F9F0F4}
\definecolor{PlumBranch}{HTML}{BE849E}

\definecolor{BenchAsset}{HTML}{4C6478}
\definecolor{BenchCAD}{HTML}{7B8D9B}
\definecolor{BenchWorld}{HTML}{A78C68}

\hypersetup{colorlinks=true,citecolor=RefBlue,linkcolor=RefBlue,urlcolor=RefBlue,
  pdfsubject={Paper template},bookmarksopen=false,pdfdisplaydoctitle=true}
\newcolumntype{Y}{>{\raggedright\arraybackslash}X}
\newcolumntype{L}[1]{>{\raggedright\arraybackslash}p{#1}}
\newcolumntype{R}[1]{>{\raggedleft\arraybackslash}p{#1}}

\hypersetup{
  colorlinks=true,
  linkcolor=cuhkpurple,
  citecolor=cuhkpurple,
  urlcolor=cuhkdeeppurple,
  pdfsubject={Paper template},
  bookmarksopen=false,
  pdfdisplaydoctitle=true
}
\title{%
  \raisebox{-0.12em}{\includegraphics[height=1em]{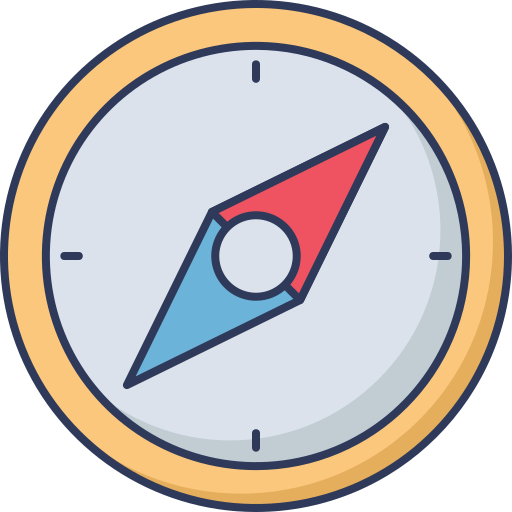}}\hspace{0.3em}%
  \gradtext{GeoCompass}: A Camera-Aware Geometric VLM for Spatial Perception and Reasoning
}
\author[1,3,*]{Yunshan Li}
\author[2]{Runyi Yang}
\author[1]{Qiaoyu Zhu}
\author[3]{Zihao Yan}
\author[3]{Zhongang Qi}
\author[3,\ddagger]{Kanzhi Wu}

\affiliation[1]{Shenzhen University}
\affiliation[2]{INSAIT, Sofia University \textquotedblleft{}St. Kliment Ohridski\textquotedblright{}}
\affiliation[3]{\mbox{vivo Mobile Communication Co., Ltd.}}

\newcommand{\projectleadnote}{\textsuperscript{\(\ddagger\)}\,Project leader. This project was jointly supervised by Kanzhi Wu and Zhongang Qi.}

\newcommand{\internshipnote}{\textsuperscript{*}\,This work was done while the first author was an intern at vivo.}

\abstract{An image records a projection of a three-dimensional scene, so the apparent positions and sizes of objects depend jointly on scene structure and camera configuration.
Viewing geometry therefore provides a common reference for reconstructing the scene and reasoning about its spatial relationships.
We introduce GeoCompass, a camera-aware geometric vision-language model that makes this connection explicit by treating camera geometry as both an input modality and a prediction target.
A dedicated camera encoder integrates supplied camera parameters into the multimodal representation, where camera tokens interact with geometric and semantic features through shared attention.
Joint geometric and language learning couples camera estimation with depth and three-dimensional scene structure, retaining geometric supervision as the model learns to answer spatial questions.
The same camera interface supports RGB-only inference through learned queries, allowing scene reconstruction and spatial reasoning directly from images.
Experiments demonstrate improved geometric perception and spatial reasoning, with all public benchmark results obtained from RGB input alone.
GeoCompass achieves the highest RE-VSI average among the evaluated models below 7B and the highest MindCube score among the compared methods.
Our code, checkpoints, and data will be publicly available soon.
}

\definecolor{rankone}{RGB}{255,191,191}
\definecolor{ranktwo}{RGB}{255,223,191}
\definecolor{rankthree}{RGB}{255,251,204}

\hypersetup{
  pdftitle={GeoCompass: A Camera-Aware Geometric VLM for Spatial Perception and Reasoning},
  pdfsubject={}
}

\fancypagestyle{projectcover}[firststyle]{%
  \fancyfoot[L]{%
    \parbox[b]{\textwidth}{%
      \hrule width 0.36\textwidth height 0.4pt
      \kern 3pt
      \footnotesize\internshipnote\par\projectleadnote
    }%
  }%
}

\begin{document}
% Give the title, abstract, and full-width teaser room on the opening page.
\newgeometry{top=1.0cm,bottom=1.7cm,left=2.5cm,right=2.5cm,headheight=52pt,headsep=-2.5mm}
\maketitle
\thispagestyle{projectcover}
\begingroup
\vspace{-6mm}
\noindent\begin{minipage}{\linewidth}
\centering
\includegraphics[width=\linewidth]{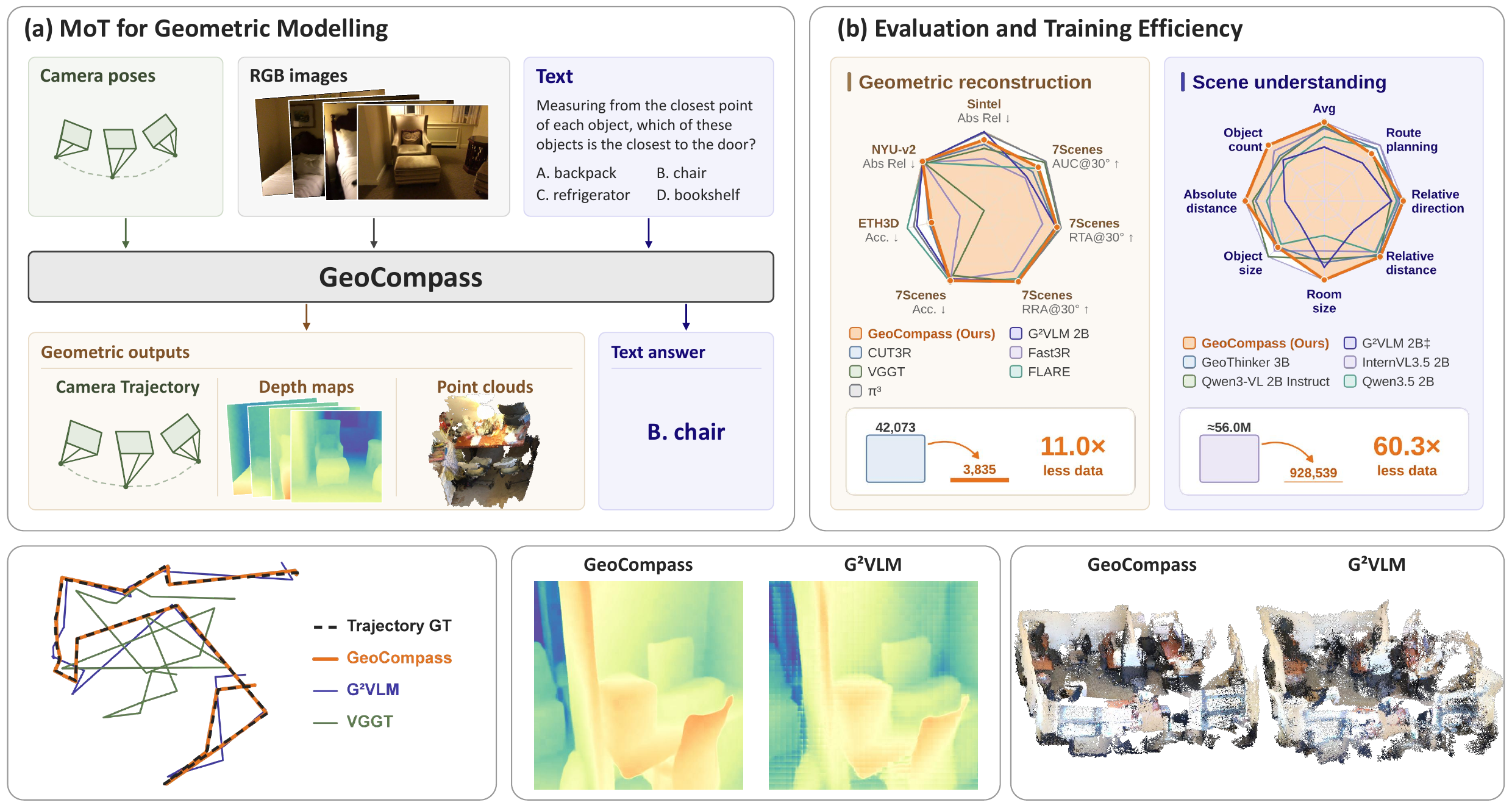}
\captionsetup{hypcap=false}
\captionof{figure}{\textbf{GeoCompass.}
  (a) Given RGB frames, optional camera poses, and a question, GeoCompass reconstructs the scene and identifies the chair as closest to the door.
  (b) Geometric reconstruction and scene understanding scores, with training dataset sizes compared against G$^2$VLM.
  \textbf{Bottom:} Qualitative comparisons of camera trajectories, depth maps, and point clouds.}
\label{fig:teaser}
\captionsetup{hypcap=true}
\end{minipage}\par
\endgroup

\restoregeometry

\section{Introduction}
\label{sec:introduction}

Spatial understanding requires relating visual evidence to the three-dimensional scene that produced it.
For an agent or robot, questions about distance, direction, and arrangement concern physical relationships, while the available images reveal those relationships from particular viewpoints.
Recent vision-language models (VLMs) have made substantial progress in visual understanding and language-based reasoning~\cite{bai2025qwen25vl,zhu2025internvl3}, yet reasoning about three-dimensional scenes remains challenging~\cite{yang2025thinkingspace}.
Connecting these capabilities requires a representation of both scene structure and the geometry of observation.

Camera geometry makes the relationship between a scene and its observations explicit.
It specifies how scene structure is projected into each image and how viewpoints relate to one another.
The same context that constrains reconstruction can also inform questions about object arrangement, distance, and direction.
Mobile sensing platforms provide camera calibration and pose estimates alongside visual observations~\cite{baruch2021arkitscenes,yeshwanth2023scannetpp}.
We treat viewing geometry as an explicit input modality for both scene reconstruction and language-based spatial reasoning.

Feed-forward geometry models recover scene structure and camera configurations directly from images~\cite{wang2024dust3r,wang2025vggt}, while models conditioned on geometric priors incorporate supplied camera information into reconstruction~\cite{keetha2025mapanything,lin2025depthanything3,peng2025omnivggt}.
Spatial VLMs connect geometric prediction and camera representations with language~\cite{hu2025g2vlm,zhao2025spacemind,yang2026cambrianp,li2026georeader}.
Together, these capabilities call for a unified formulation in which supplied viewing geometry informs both native scene prediction and language-based spatial reasoning.

We introduce GeoCompass, a camera-aware geometric VLM that uses viewing geometry as shared context for spatial perception and reasoning.
As illustrated in Fig.~\ref{fig:teaser}(a), the model reconstructs a scene and answers questions about its spatial relationships from the same visual observations.
Camera representations interact with geometric and semantic features through shared multimodal attention, making the viewing configuration available to both scene estimation and language interpretation.
Learned camera queries provide the same interface when camera parameters are unavailable.
GeoCompass therefore treats camera geometry as both an input condition and a prediction target, unifying scene estimation and spatial reasoning in the same model.

We connect these capabilities through joint geometric and language learning.
Geometric pretraining jointly supervises local scene structure, its arrangement across views, and camera relations under a shared geometric scale.
During spatial instruction tuning, language supervision is coupled with the geometric objective.
Geometry therefore remains an explicit training signal as the model learns to interpret and express spatial relationships in language.

We further introduce a real-world spatial understanding benchmark built from visual observations captured on edge devices and camera poses estimated during acquisition.
The benchmark assesses object relationships and physical properties under these practical sensing conditions.

We evaluate GeoCompass on geometric perception and spatial reasoning benchmarks.
The model combines native geometric prediction with strong question-answering performance, leading the evaluated compact models on RE-VSI and the compared methods on MindCube.

Our contributions are summarized as follows:
\begin{itemize}
    \item We introduce GeoCompass, a camera-aware geometric VLM that connects scene estimation and spatial reasoning through viewing geometry, with a unified interface for observations with or without camera parameters.

    \item We develop a joint learning formulation that couples reconstruction with camera estimation and retains geometric supervision during spatial instruction tuning, grounding spatial reasoning in scene geometry.

    \item We introduce a real-world spatial understanding benchmark using device captures and online camera pose estimates, enabling evaluation of object relationships and physical properties under practical sensing conditions.
\end{itemize}

\section{Related Work}
\label{sec:related}

\paragraph{Feed-forward geometric reconstruction.}
Recent feed-forward methods learn scene geometry directly from images,
bringing depth estimation, camera recovery, and 3D reconstruction into a
shared prediction framework.
DUSt3R~\cite{wang2024dust3r} regresses pixel-aligned point maps from image
pairs without requiring known calibration or poses, and combines pairwise
predictions through global alignment.
MASt3R~\cite{leroy2024mast3r} extends this representation with dense local
descriptors and matching supervision to improve image correspondence.
VGGT~\cite{wang2025vggt} jointly predicts camera parameters, depth maps,
point maps, and tracking features through a shared Transformer with
alternating frame-wise and global attention.
$\pi^3$~\cite{wang2025pi3} adopts a permutation-equivariant architecture
that predicts local point maps and camera poses using relative pose
supervision.
These methods establish dense geometric representations that connect
individual observations to 3D scene structure and provide
a basis for geometry-grounded understanding.

\paragraph{Camera and scene conditioning.}
Camera calibration, pose estimates, and depth measurements provide
additional information for recovering scene geometry.
Pow3R~\cite{jang2025pow3r} incorporates available intrinsics, relative
poses, and depth into the DUSt3R framework through dedicated conditioning
modules.
MapAnything~\cite{keetha2025mapanything} supports heterogeneous geometric
inputs and factors scene reconstruction into rays, depth, camera poses,
and a metric scale.
Depth Anything 3~\cite{lin2025depthanything3} encodes supplied camera parameters into
tokens that interact with image features, supporting reconstruction with
or without known cameras.
OmniVGGT~\cite{peng2025omnivggt} introduces adapters for camera and depth
information and trains with varying subsets of available modalities.
The representation of camera geometry has also been studied at the
attention level.
PRoPE~\cite{li2025prope} encodes relative projective relationships between
camera frustums through positional encoding.
These approaches establish several ways to incorporate known viewing
geometry into visual representations and geometric prediction.

\paragraph{Geometric perception and spatial reasoning in VLMs.}
Spatial supervision and geometric representations offer complementary
ways to develop spatial reasoning in vision-language models.
SpatialVLM~\cite{chen2024spatialvlm} constructs large-scale spatial
question-answering data to learn qualitative and quantitative relations,
while SpatialRGPT~\cite{cheng2024spatialrgpt} combines region
representations with optional depth information for grounded spatial
reasoning.
DepthLM~\cite{cai2025depthlm} studies metric depth prediction through
language responses at queried image locations, and
DepthVLM~\cite{yu2026depthvlm} equips a VLM with a dense depth head while
retaining language outputs.
For multiview understanding, VLM-3R~\cite{fan2025vlm3r} fuses geometric
and camera-view features from a pretrained reconstruction model with
visual tokens.
G$^2$VLM~\cite{hu2025g2vlm} unifies native 3D reconstruction and spatial
reasoning through geometric and semantic experts that interact via
shared self-attention.
Camera information further supports this connection:
SpaceMind~\cite{zhao2025spacemind} uses image-derived camera features to
guide geometric and semantic fusion, while
Cambrian-P~\cite{yang2026cambrianp} introduces learnable camera tokens
and pose supervision within a video VLM.
GeoReader~\cite{li2026georeader} learns continuous tokens from explicit
pose and depth signals through geometry-description supervision with a
frozen VLM, then preserves this interface during spatial
question-answering training.
Building on unified geometric and semantic modeling, GeoCompass
incorporates supplied camera parameters into the representations
used for both geometric prediction and spatial question answering.
Its per-view image-camera interactions make the viewing configuration
available to the geometric and semantic pathways, connecting native scene
reconstruction with language-based interpretation of spatial relationships.

\section{Method}
\label{sec:method}

\begin{figure}[!htbp]
    \centering
    \includegraphics[width=\linewidth]{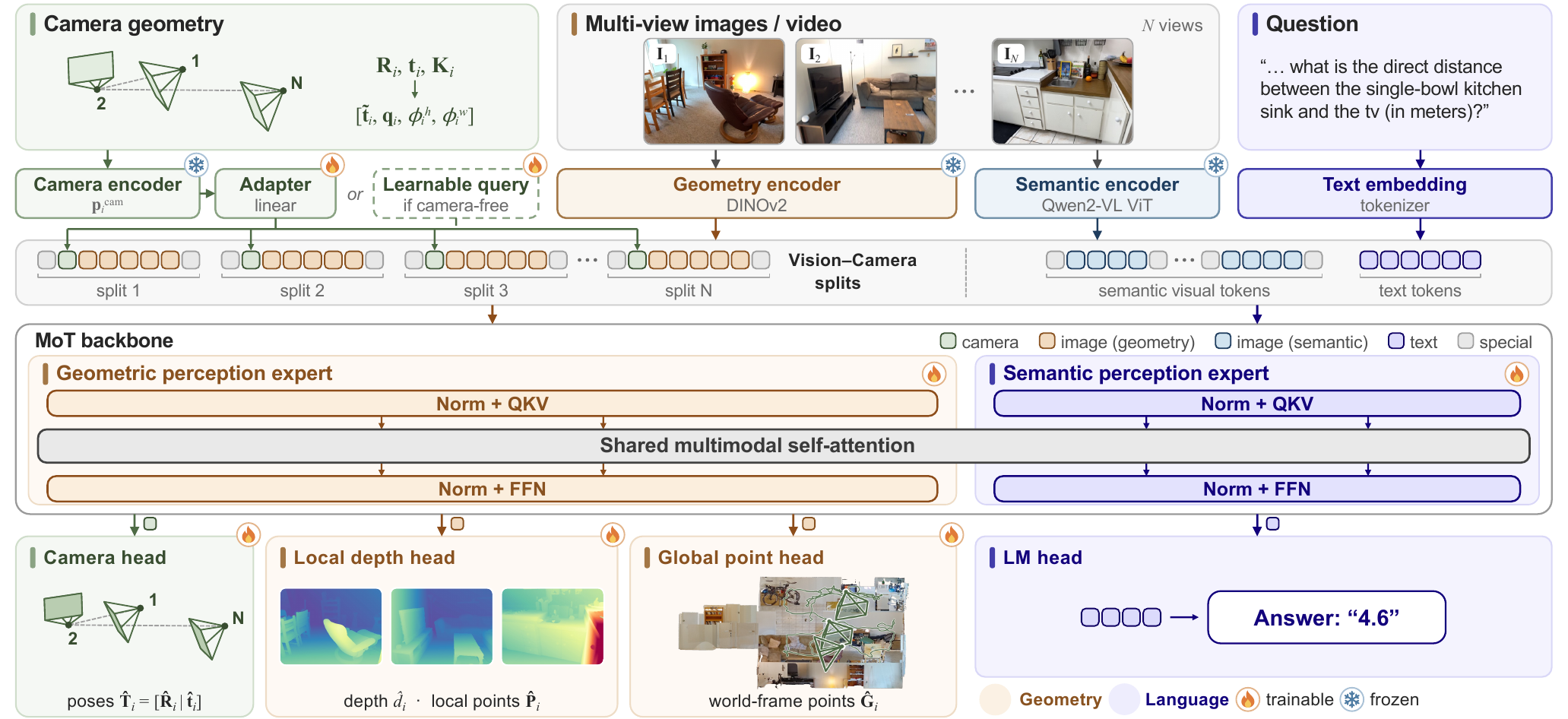}
\caption{
\textbf{Overview of GeoCompass.}
GeoCompass integrates visual observations, optional camera parameters, and language for geometric perception and spatial reasoning.
}
    \label{fig:method}
\end{figure}

GeoCompass introduces a unified camera-aware framework for spatial perception and reasoning, as seen in~\ref{fig:method}.
We first describe the camera input representation (Sec.~\ref{sec:input}). We then present frame-level token packing, dual-expert routing, and geometric decoding (Sec.~\ref{sec:architecture}), followed by the two-stage training protocol (Sec.~\ref{sec:training}).

\subsection{Problem Formulation}
\label{sec:input}

Let $(\mathbf{I}_i)_{i=1}^N$ be an ordered sequence of RGB views. When camera parameters are available, each view has a camera-to-world pose $\mathbf{T}_i=(\mathbf{R}_i,\mathbf{t}_i)$ and intrinsics $\mathbf{K}_i$ at the input image resolution. Following Depth Anything 3~\cite{lin2025depthanything3}, we express each pose in the coordinate system of the first view, $\bar{\mathbf{T}}_i=\mathbf{T}_1^{-1}\mathbf{T}_i=(\bar{\mathbf{R}}_i,\bar{\mathbf{t}}_i)$. This expresses the relative camera geometry independently of the dataset's choice of world origin and axes.

We encode each camera as a nine-dimensional state
\begin{equation}
    \label{eq:camera-state}
    \mathbf{p}_i^{\mathrm{cam}} =
    [\tilde{\mathbf{t}}_i^\top,\mathbf{q}_i^\top,\phi_i^h,\phi_i^w]^\top
    \in\mathbb{R}^9,
\end{equation}
where $\tilde{\mathbf{t}}_i=\bar{\mathbf{t}}_i/s_{\mathrm{cam}}$ is the camera center in the reference frame, normalized by a scene scale derived from the median camera-center distance to the first view. The unit quaternion $\mathbf{q}_i$ represents the relative orientation $\bar{\mathbf{R}}_i$. For an image of size $H\times W$ with focal lengths $(f_{x,i},f_{y,i})$, the vertical and horizontal fields of view are $\phi_i^h=2\arctan(H/(2f_{y,i}))$ and $\phi_i^w=2\arctan(W/(2f_{x,i}))$, respectively.

\paragraph{Camera Tokens and Learnable Queries.}
Each frame contributes one camera token $\mathbf{z}_i^{\mathrm{cam}}$. In conditioned mode, a camera encoder~\cite{lin2025depthanything3} contextualizes the camera states across the scene, and a linear adaptor projects the output for frame $i$ into the backbone embedding space. In query mode, a learned embedding occupies the same slot, with one embedding for the first view and another shared by subsequent views. In mixed mode, we sample this choice once per sequence with available camera parameters and use queries for sequences without them.

\subsection{Unified Architecture via Dual-Expert Routing}
\label{sec:architecture}

\paragraph{Frame-Level Token Packing and M-RoPE Indices.}
For each frame $i$, we place its camera token before the grid of geometric patch tokens extracted from $\mathbf{I}_i$. Omitting visual boundary tokens, the geometry segment is
\begin{equation}
    S_i^{\mathrm{geo}}=[\,\mathbf{z}_i^{\mathrm{cam}},\,\mathbf{Z}_i^{\mathrm{patch}}\,].
\end{equation}

Let $p_i$ be the position index of the camera slot and $b_i=p_i+1$ the starting index of the patch grid. For a patch at zero-based row $r$ and column $c$, we assign
\begin{equation}
    \boldsymbol{\pi}_i^{\mathrm{cam}}=(p_i,p_i,p_i), \qquad
    \boldsymbol{\pi}_{i,r,c}^{\mathrm{patch}}=(b_i,b_i+r,b_i+c).
\end{equation}
All patches in frame $i$ share the temporal index $p_i+1$, while the other two indices preserve their grid coordinates. The backbone uses these indices to apply multimodal rotary positional encoding (M-RoPE) to attention queries and keys.

\paragraph{Dual-Expert Routing.}
Following Mixture-of-Transformer-Experts (MoT) designs~\cite{liang2025mot,deng2025bagel,hu2025g2vlm}, GeoCompass employs a semantic perception expert (initialized from the pretrained VLM) and a geometric perception expert.
The backbone applies expert-specific attention projections and feed-forward layers to the routed tokens. Tokens interact through attention over the packed sequence according to the attention mask.

\paragraph{Geometric Decoding from Multimodal Tokens.}
After the backbone contextualizes the packed sequence, we decode each frame's pose from its camera token and its dense point maps from its geometric patch tokens. For each view, the local point map gives the 3D position of each pixel in that view's camera frame, while the global point map expresses the same pixels in the first camera's frame.

For frame $i$, the pose head predicts a translation $\hat{\mathbf{t}}_i$ and a $3\times3$ matrix whose rows we normalize before projecting it onto $SO(3)$ by SVD to obtain $\hat{\mathbf{R}}_i$. The local decoder predicts three values $a_i(\mathbf{u}), b_i(\mathbf{u}), \ell_i(\mathbf{u})$ for each pixel $\mathbf{u}$. With optical-axis depth $\hat{d}_i(\mathbf{u})=\exp(\ell_i(\mathbf{u}))$, we recover the corresponding local 3D point in camera coordinates as
\begin{equation}
    \hat{\mathbf{P}}_i(\mathbf{u})
    = \hat{d}_i(\mathbf{u})\,[a_i(\mathbf{u}),b_i(\mathbf{u}),1]^\top.
\end{equation}
A separate decoder conditions on the first view's patch features and directly predicts a global point map $\hat{\mathbf{G}}_i$ for each view. Supervising these maps in the same reference frame provides a pixelwise training signal across views~\cite{hu2025g2vlm}.

\paragraph{Reconstruction at Inference.}
The third coordinate of $\hat{\mathbf{P}}_i$ gives the depth map for view $i$. To assemble the scene point cloud, we transform each local point map into a common reconstruction frame using its predicted pose,
\begin{equation}
    \hat{\mathbf{X}}_i(\mathbf{u})
    = \hat{\mathbf{R}}_i\hat{\mathbf{P}}_i(\mathbf{u})+\hat{\mathbf{t}}_i.
\end{equation}
The full reconstruction decoder also returns the directly predicted map $\hat{\mathbf{G}}_i$. We use the pose-transformed maps $\{\hat{\mathbf{X}}_i\}_{i=1}^N$ for point-cloud export.

\subsection{Two-Stage Training}
\label{sec:training}

We train GeoCompass through a two-stage paradigm: a geometric pretraining stage and a multimodal semantic alignment stage that connects geometric perception with language-based spatial reasoning.

\paragraph{Stage 1: Scale-Coupled Geometric Pretraining.}
We jointly supervise local point maps, global point maps, and camera poses. To keep these predictions on a common scale, we estimate one scalar per scene by aligning the predicted local points to their ground truth. We use this same scalar for both point maps and for relative camera translations across all views.

Let $v=(i,\mathbf{u})$ index a pixel in view $i$, $\mathcal{V}_{\mathrm{pix}}$ the valid pixels across the scene, and $\mathcal{A}$ the entries obtained by resampling those pixels for alignment. Before alignment, we normalize the predicted points and translations by the mean norm $\bar{p}$ of valid local predictions to obtain $(\tilde{\mathbf{P}}_v,\tilde{\mathbf{G}}_v,\tilde{\mathbf{t}}_i)=(\hat{\mathbf{P}}_v,\hat{\mathbf{G}}_v,\hat{\mathbf{t}}_i)/\bar{p}$, and normalize the ground-truth targets by the mean norm $\bar{g}$ of valid ground-truth points in the first-camera frame to obtain $(\tilde{\mathbf{P}}_v^{\mathrm{gt}},\tilde{\mathbf{G}}_v^{\mathrm{gt}},\tilde{\mathbf{t}}_i^{\mathrm{gt}})=(\mathbf{P}_v^{\mathrm{gt}},\mathbf{G}_v^{\mathrm{gt}},\mathbf{t}_i^{\mathrm{gt}})/\bar{g}$. With $w_v$ denoting the inverse of the stabilized ground-truth depth at $v$, the alignment scale is
\begin{equation}
    \label{eq:shared-scale}
    a^*\in\arg\min_{a\in\mathbb{R}}
    \sum_{v\in\mathcal{A}}w_v\|a\tilde{\mathbf{P}}_v-\tilde{\mathbf{P}}_v^{\mathrm{gt}}\|_1,
    \qquad s^*=|a^*|.
\end{equation}
With $s^*$ held fixed, we compare $s^*\tilde{\mathbf{P}}_v$ and $s^*\tilde{\mathbf{G}}_v$ to their respective normalized targets over all valid pixels. Averaging the weighted errors over pixels and their three coordinates gives the joint loss for local and global point reconstruction:
\begin{equation}
    \label{eq:point-loss}
    \mathcal{L}_{\mathrm{pts}} =
    \frac{1}{3|\mathcal{V}_{\mathrm{pix}}|}
    \sum_{v\in\mathcal{V}_{\mathrm{pix}}} w_v
    \left(\|s^*\tilde{\mathbf{P}}_v-\tilde{\mathbf{P}}_v^{\mathrm{gt}}\|_1
    +\|s^*\tilde{\mathbf{G}}_v-\tilde{\mathbf{G}}_v^{\mathrm{gt}}\|_1\right).
\end{equation}
For datasets selected for surface-normal supervision, we also penalize disagreement between local surface normals away from depth discontinuities.

We supervise all ordered view pairs $\mathcal{P}=\{(i,j):i\ne j\}$ using relative poses $\mathbf{T}_{i\leftarrow j}=\mathbf{T}_i^{-1}\mathbf{T}_j$. Let $\Delta\mathbf{t}_{ij}=s^*\tilde{\mathbf{t}}_{i\leftarrow j}-\tilde{\mathbf{t}}^{\mathrm{gt}}_{i\leftarrow j}$ denote the residual between the scaled relative translation $\tilde{\mathbf{t}}_{i\leftarrow j}=\hat{\mathbf{R}}_i^\top(\tilde{\mathbf{t}}_j-\tilde{\mathbf{t}}_i)$ and its normalized target, and let $\theta_{ij}$ be the angular distance between the predicted and target relative rotations. Let $h_\delta$ denote the scalar Huber penalty with threshold $\delta$, and $\lambda_{\mathrm{trans}}$ the weight of the translation term relative to the rotation term. The pose loss is
\begin{equation}
    \label{eq:camera-loss}
    \mathcal{L}_{\mathrm{cam}}=\frac{1}{|\mathcal{P}|}
    \sum_{(i,j)\in\mathcal{P}}
    \left[\frac{\lambda_{\mathrm{trans}}}{3}\sum_{k=1}^{3} h_{\delta}(\Delta t_{ij,k})+\theta_{ij}\right].
\end{equation}
For depth-supervised scenes, the visual geometry (VG) objective combines all three supervision terms:
\begin{equation}
    \label{eq:vg-loss}
    \mathcal{L}_{\mathrm{VG}}=\mathcal{L}_{\mathrm{pts}}+\lambda_{\mathrm{normal}}\mathcal{L}_{\mathrm{normal}}+\lambda_{\mathrm{cam}}\mathcal{L}_{\mathrm{cam}},
\end{equation}
where $\lambda_{\mathrm{normal}}$ and $\lambda_{\mathrm{cam}}$ weight the normal and camera losses, respectively. We set $\lambda_{\mathrm{normal}}=0$ when surface-normal supervision is unavailable for the current scene.

\begin{figure}[!htbp]
    \centering
    \includegraphics[width=\columnwidth]{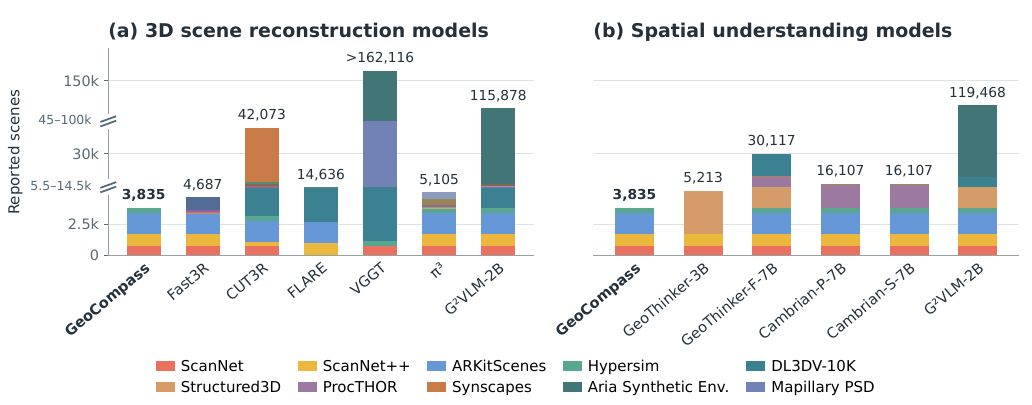}
    \caption{Training datasets of selected 3D reconstruction and spatial understanding models. Each color denotes a source dataset. Bar labels sum the published catalog sizes of sources with scene counts. Both panels use the same axis breaks.}
    \label{fig:training-scene-sources}
\end{figure}

For pose-only scenes, we bypass the point decoders. We express each trajectory relative to its own first pose and divide its translations by the root-mean-square distance of the remaining camera centers from the first, clamped to a minimum divisor $\epsilon_{\mathrm{rms}}$. We apply Eq.~\ref{eq:camera-loss} to these independently normalized trajectories with unit scale. In mixed batches, pose supervision covers all supervised scenes and point supervision covers only depth-supervised scenes.

\paragraph{Stage 2: Multimodal Semantic Alignment.}
For each frame, we prepend its semantic image tokens $\mathbf{Z}_i^{\mathrm{sem}}$ to the geometry segment. Omitting visual boundary tokens, the resulting attention split is
\begin{equation}
    S_i^{\mathrm{SFT}}=[\,\mathbf{Z}_i^{\mathrm{sem}},\,\mathbf{z}_i^{\mathrm{cam}},\,\mathbf{Z}_i^{\mathrm{patch}}\,].
\end{equation}
Question and answer tokens follow the visual splits.

For spatial instruction tuning, we supervise answer tokens with cross-entropy (CE). In the joint configuration, the visual and camera encoders are frozen while the semantic and geometric experts are trained. Samples with geometric supervision additionally contribute the visual geometry loss $\mathcal{L}_{\mathrm{VG}}$ through the reconstruction decoders. In the CE-only configuration, we freeze the geometry branch and update the semantic expert using answer-token CE.

\subsection{Implementation Details and Datasets}
\label{sec:implementation}

\paragraph{Training Data.}
Instead of relying on massive-scale collections, we curate a focused set of datasets to establish effective 3D spatial priors. For geometric pretraining, we utilize ScanNet~\cite{dai2017scannet}, ScanNet++~\cite{yeshwanth2023scannetpp}, and ARKitScenes~\cite{baruch2021arkitscenes} to provide foundational real indoor structures. We further diversify the observations with Hypersim~\cite{roberts2021hypersim} for synthetic scenes with dense depth, and SpatialVID-HQ~\cite{wang2025spatialvid} for video sequences with camera trajectories to provide robust pose supervision.
The four sources with published scene counts total 3,835 scenes and form the GeoCompass bar in both panels of Fig.~\ref{fig:training-scene-sources}.
For the multimodal semantic alignment stage, we exclusively use VSI-590K as our sole source of question-answer pairs for spatial instruction tuning.

\paragraph{Implementation Details.}
We train on a single node with eight NVIDIA H20 GPUs using AdamW with cosine decay and bfloat16 mixed precision.
Geometric pretraining samples 2 to 24 views per scene and runs 80K updates at $224\times224$ (peak learning rate $5\times10^{-5}$), followed by 20K updates at $518\times518$ ($2\times10^{-5}$); $80\%$ of the scenes receive supplied cameras and the rest use learned queries.
Instruction tuning freezes the visual and camera encoders and trains both experts with the joint VG+CE objective for 15K updates, keeping the same mixture of supplied cameras and learned queries, with up to 32 views per question at $224\times224$ (peak learning rate $2\times10^{-5}$).
For the losses, we fit the shared scale on 4,096 resampled points per scene and set $\delta=0.1$, $\lambda_{\mathrm{trans}}=100$, $\lambda_{\mathrm{cam}}=0.2$, $\lambda_{\mathrm{normal}}=1$ (ScanNet, ScanNet++, and Hypersim), and $\epsilon_{\mathrm{rms}}=0.1$.

\subsection{GeoCompass-Data: An On-Device Spatial Benchmark}
\label{sec:benchmark}

GeoCompass targets spatial understanding on edge devices.
To evaluate spatial reasoning in this setting, we construct GeoCompass-Data, a benchmark captured entirely with edge devices, which provide the camera pose of every frame to assist spatial reasoning.

\begin{center}
\begin{minipage}{\columnwidth}
    \centering
    \includegraphics[width=\linewidth]{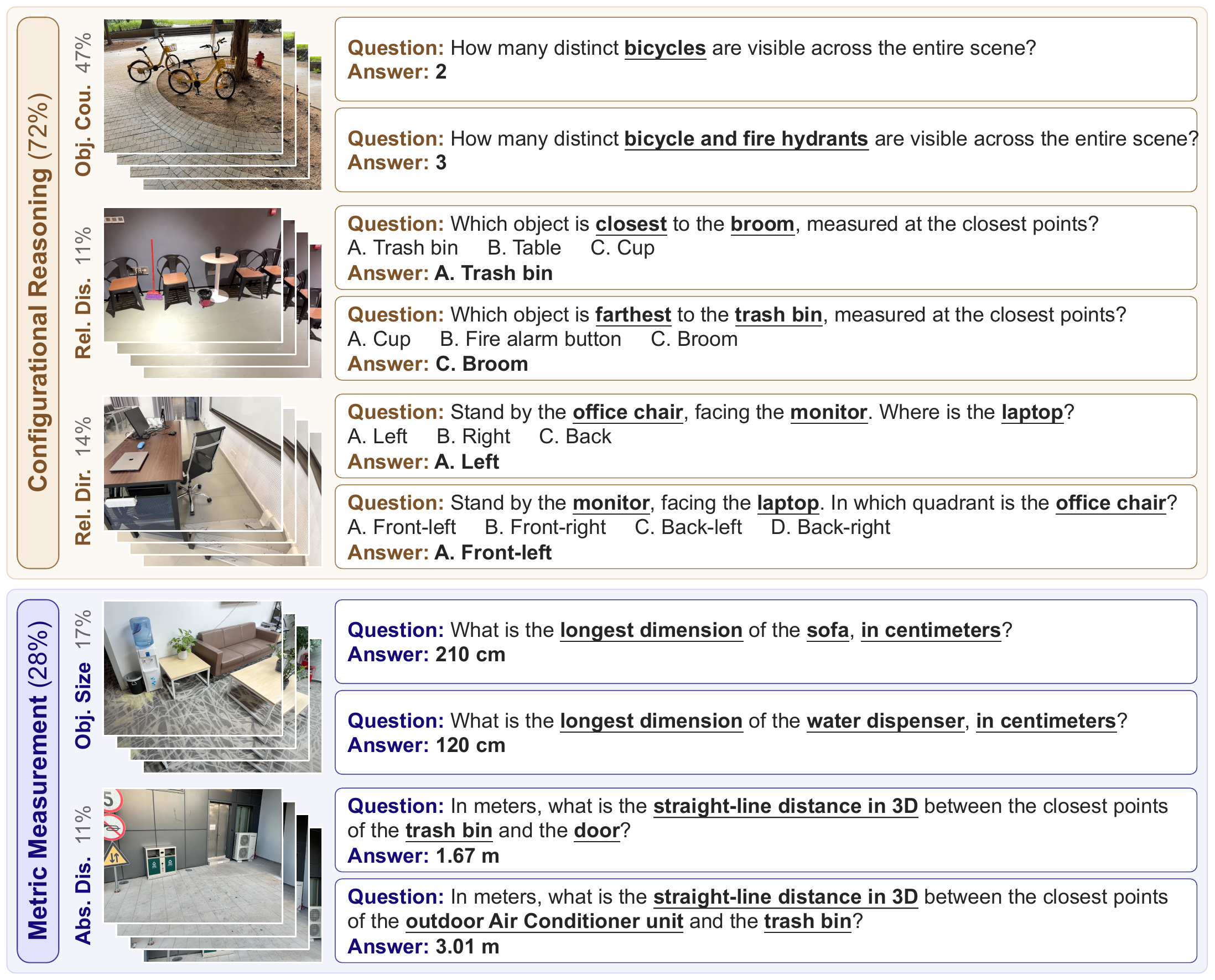}
    \captionsetup{hypcap=false}
    \captionof{figure}{Examples and category distribution of GeoCompass-Data questions.}
    \label{fig:geocompass-benchmark}
\end{minipage}
\end{center}

\paragraph{Data capture.}
Each scene is recorded with an edge device running on-device real-time trajectory estimation.
The device computes the camera trajectory online from visual and IMU measurements, and we keep these real-time poses rather than replacing them with offline, high-precision reconstruction.
The benchmark comprises 80 real-world scenes spanning indoor and outdoor environments, with more than 800 QA pairs.

\paragraph{Question design.}
\label{sec:qa_construction}
To use the same question types across indoor and outdoor scenes, we focus on relations and metric properties between objects and omit boundary-relative questions that depend on features such as walls or room corners.
The protocol defines ten subtypes in five categories, grouped into two tasks (Fig.~\ref{fig:geocompass-benchmark}).
\textit{Configurational reasoning} requires no absolute scale:
\textbf{object counting} (single- and two-category, without double-counting across frames);
\textbf{relative distance}, which asks for the closest or farthest candidate object relative to a reference object by boundary-to-boundary distance;
and \textbf{relative direction}, which asks for the direction of object C for an observer standing at object A and facing toward or away from object B, either as a 3-way choice (left, right, or back, with back defined as a turn of at least $135^\circ$) or as a 4-way choice (front-left, front-right, back-left, or back-right).
\textit{Metric measurement} requires metric scale:
\textbf{object size}, the longest dimension of object's 3D bounding box in centimeters,
and \textbf{absolute distance}, the shortest boundary-to-boundary distance between two objects in meters.
Together, these questions assess object relations and metric properties across multiple observed viewpoints.

\paragraph{Metrics.}
\label{sec:benchmark_metrics}
Configurational reasoning tasks are scored by accuracy with exact option matching, and metric measurement tasks by mean relative accuracy (MRA), which averages accuracy over multiple relative-error tolerances.

\section{Experiments}
\label{sec:experiments}

We evaluate GeoCompass on a range of 3D tasks, using RGB input only.
For visual geometry, we evaluate camera pose estimation on 7Scenes~\cite{shotton2013scene}, monocular depth estimation on Sintel~\cite{butler2012sintel} and NYU-v2~\cite{silberman2012nyu}, and point map estimation on ETH3D~\cite{schops2017eth3d} and 7Scenes (\S\ref{sec:exp-geometry}).
For spatial understanding and reasoning, we evaluate on VSI-Bench~\cite{yang2025thinkingspace}, RE-VSI~\cite{zhang2026revsi}, MMSI-Bench~\cite{yang2025mmsibench}, MindCube~\cite{yin2025mindcube}, and our on-device benchmark (\S\ref{sec:exp-spatial}).
GeoCompass performs comparably to feed-forward reconstruction methods on visual geometry and ranks among the best models of comparable size on spatial reasoning.
We further discuss our design through an ablation study (\S\ref{sec:exp-ablation}).

\subsection{Visual Geometry Results}
\label{sec:exp-geometry}

\begin{table}[!htbp]
    \centering
    \small
    \setlength{\tabcolsep}{2.5pt}
    \renewcommand{\arraystretch}{0.95}
    \resizebox{\textwidth}{!}{%
    \begin{tabular}{l|cccc|cccc|ccc}
        \toprule
        \multicolumn{1}{c|}{\multirow{3}{*}{\textbf{Model}}}
        & \multicolumn{4}{c|}{\textbf{Depth Estimation}}
        & \multicolumn{4}{c|}{\textbf{Point Estimation}}
        & \multicolumn{3}{c}{\textbf{Camera Pose Estimation}} \\
        \cmidrule(lr){2-5}\cmidrule(lr){6-9}\cmidrule(lr){10-12}
        & \multicolumn{2}{c}{\textbf{Sintel}}
        & \multicolumn{2}{c|}{\textbf{NYU-v2}}
        & \multicolumn{2}{c}{\textbf{ETH3D}}
        & \multicolumn{2}{c|}{\textbf{7Scenes}}
        & \multicolumn{3}{c}{\textbf{7Scenes}} \\
        \cmidrule(lr){2-3}\cmidrule(lr){4-5}
        \cmidrule(lr){6-7}\cmidrule(lr){8-9}\cmidrule(lr){10-12}
        & Abs Rel$\downarrow$ & $\delta<1.25\uparrow$
        & Abs Rel$\downarrow$ & $\delta<1.25\uparrow$
        & Acc.$\downarrow$ & Comp.$\downarrow$
        & Acc.$\downarrow$ & Comp.$\downarrow$
        & RRA@30$^\circ\uparrow$ & RTA@30$^\circ\uparrow$ & AUC@30$^\circ\uparrow$ \\
        \midrule
        Fast3R~\cite{yang2025fast3r} & 0.544 & 0.509 & 0.093 & 0.898 & 0.832 & 0.978 & 0.040 & 0.056 & 85.317 & 75.595 & 55.417 \\
        CUT3R~\cite{wang2025cut3r} & 0.418 & 0.520 & 0.081 & 0.914 & 0.617 & 0.747 & \cellcolor{ranktwo}0.023 & \cellcolor{rankthree}0.027 & \cellcolor{ranktwo}98.611 & 92.063 & 65.742 \\
        FLARE~\cite{zhang2025flare} & 0.606 & 0.402 & 0.089 & 0.898 & \cellcolor{rankone}0.464 & \cellcolor{rankthree}0.664 & \cellcolor{rankone}0.019 & \cellcolor{ranktwo}0.026 & \cellcolor{rankthree}96.032 & 92.857 & 71.534 \\
        VGGT~\cite{wang2025vggt} & 0.454 & 0.502 & 0.109 & 0.875 & 1.062 & 1.090 & 0.103 & 0.064 & \cellcolor{rankone}100.000 & \cellcolor{ranktwo}98.413 & \cellcolor{ranktwo}81.839 \\
        $\pi^3$~\cite{wang2025pi3} & \cellcolor{ranktwo}0.317 & \cellcolor{ranktwo}0.592 & \cellcolor{rankone}0.068 & \cellcolor{ranktwo}0.940 & \cellcolor{ranktwo}0.511 & \cellcolor{rankone}0.441 & 0.040 & 0.037 & \cellcolor{rankone}100.000 & \cellcolor{rankone}99.405 & \cellcolor{rankone}83.552 \\
        G$^2$VLM~\cite{hu2025g2vlm} & \cellcolor{rankone}0.306 & \cellcolor{rankthree}0.554 & \cellcolor{rankthree}0.073 & \cellcolor{rankthree}0.936 & \cellcolor{rankthree}0.531 & \cellcolor{ranktwo}0.590 & 0.057 & 0.030 & \cellcolor{rankone}100.000 & 92.857 & 57.659 \\
        \midrule
        \textbf{GeoCompass (Ours)} & \cellcolor{rankthree}0.378 & \cellcolor{rankone}0.604 & \cellcolor{ranktwo}0.069 & \cellcolor{rankone}0.943 & 0.634 & 1.085 & \cellcolor{rankthree}0.032 & \cellcolor{rankone}0.022 & \cellcolor{rankone}100.000 & \cellcolor{rankthree}94.246 & \cellcolor{rankthree}73.485 \\
        \bottomrule
    \end{tabular}%
    }
    \caption{Visual geometry results on depth, point map, and camera pose estimation. In all tables, red, orange, and yellow highlight the first, second, and third best results, respectively; ties share a rank. Depth and point results for Fast3R, CUT3R, and FLARE follow G$^2$VLM~\cite{hu2025g2vlm}; all other baseline results are evaluated by ourselves. All methods take RGB input only. Camera pose is evaluated on 504 image pairs from 18 sequences of 7Scenes. GeoCompass is trained at $224\times224$ resolution.}
    \label{tab:visual_geometry}
\end{table}

\paragraph{Camera pose estimation.}
Following prior work~\cite{wang2024dust3r,wang2025vggt}, we evaluate relative camera pose on 7Scenes~\cite{shotton2013scene}.
For each sequence, we uniformly sample eight frames, form all frame pairs, and report RRA, RTA, and AUC at 30$^\circ$.
As shown in Table~\ref{tab:visual_geometry}, GeoCompass achieves on-par RRA and competitive RTA and AUC, with a clear gain over G$^2$VLM~\cite{hu2025g2vlm}.
It trails only the dedicated reconstruction models $\pi^3$ and VGGT, mainly at tight angular thresholds.

\paragraph{Monocular depth estimation.}
Following G$^2$VLM, we evaluate on Sintel~\cite{butler2012sintel} and NYU-v2~\cite{silberman2012nyu}, aligning each prediction to the ground truth with a per-image scale, and report Abs Rel and $\delta<1.25$.
GeoCompass performs on par with feed-forward reconstruction methods such as VGGT and $\pi^3$, and achieves the best $\delta<1.25$ on both datasets.

\paragraph{Point map estimation.}
Under the same protocol, we evaluate multi-view point maps on 7Scenes and ETH3D~\cite{schops2017eth3d}, sampling keyframes with a stride of 40 and 5, respectively.
Predictions are aligned to the ground truth with a Sim(3) Umeyama alignment followed by ICP, and we report Accuracy (Acc.) and Completion (Comp.).
On 7Scenes, GeoCompass achieves the best completion and competitive accuracy.
It is weaker on ETH3D, which contains many outdoor scenes, while our training data is mostly indoor.

\subsection{Spatial Understanding and Reasoning Results}

\begin{table}[!htbp]
\centering
\small
\setlength{\tabcolsep}{2.5pt}
\renewcommand{\arraystretch}{0.95}
\resizebox{\textwidth}{!}{%
\begin{tabular}{ll|c|cccc|cccc}
\toprule
\multirow{2}{*}{Model} & \multirow{2}{*}{LM} &
& \multicolumn{4}{c|}{Numerical Answer}
& \multicolumn{4}{c}{Multiple-Choice Answer} \\
\cmidrule(lr){4-7} \cmidrule(lr){8-11}
& & Avg. & Obj. Count & Abs. Dist. & Obj. Size & Room Size
& Rel. Dist. & Rel. Dir. & Route Plan & Appr. Order \\
\midrule
\multicolumn{11}{l}{\textit{Baselines}} \\
Chance Level (Random) & -- & -- & -- & -- & -- & -- & 25.0 & 36.1 & 28.3 & 25.0 \\
Chance Level (Frequency) & -- & 34.0 & 62.1 & 32.0 & 29.9 & 33.1 & 25.1 & 47.9 & 28.4 & 25.2 \\
\midrule
\multicolumn{11}{l}{\textit{7B and above}} \\
Qwen2.5-VL-7B~\cite{bai2025qwen25vl} & Qwen2.5-7B & 29.3 & 25.2 & 10.5 & 36.4 & 29.6 & 38.4 & 38.0 & 29.8 & 26.8 \\
VLM-3R-7B~\cite{fan2025vlm3r} & Qwen2-7B & 60.9 & 70.2 & 49.4 & 69.2 & 67.1 & 65.4 & 80.5 & 45.4 & 40.1 \\
Cambrian-P-7B~\cite{yang2026cambrianp} & Qwen2.5-7B & 73.7 & 74.9 & 60.1 & 76.0 & 76.9 & 74.8 & 89.5 & 52.6 & 85.0 \\
\midrule
\multicolumn{11}{l}{\textit{Below 7B}} \\
InternVL3.5-2B~\cite{wang2025internvl35} & Qwen3-1.7B & \cellcolor{rankone}52.7 & \cellcolor{rankone}68.8 & \cellcolor{rankthree}39.6 & \cellcolor{rankthree}65.1 & 51.6 & \cellcolor{ranktwo}55.6 & 46.4 & \cellcolor{rankone}37.6 & \cellcolor{ranktwo}56.6 \\
Qwen3-VL-2B-Instruct~\cite{bai2025qwen3vl} & Qwen3-1.7B & \cellcolor{rankthree}50.7 & 58.6 & \cellcolor{ranktwo}42.0 & \cellcolor{rankone}70.7 & 51.3 & \cellcolor{rankthree}51.7 & 42.6 & 28.9 & \cellcolor{rankone}59.7 \\
Qwen3.5-2B~\cite{qwen35} & Qwen3.5-2B & 46.6 & 47.9 & 37.2 & 63.6 & 42.8 & 49.7 & \cellcolor{ranktwo}47.0 & \cellcolor{ranktwo}35.1 & \cellcolor{rankthree}49.7 \\
GeoThinker-3B~\cite{li2026geothinker} & Qwen2.5-3B & 48.6 & \cellcolor{rankthree}67.4 & 36.0 & 56.1 & \cellcolor{ranktwo}60.5 & 45.5 & \cellcolor{rankthree}46.6 & \cellcolor{rankthree}34.5 & 42.1 \\
G$^2$VLM-2B$^\ddagger$~\cite{hu2025g2vlm} & Qwen2-1.5B & 37.4 & 62.7 & 26.0 & 29.0 & \cellcolor{rankthree}60.0 & 24.9 & 40.4 & 30.9 & 25.1 \\

\midrule
\textbf{GeoCompass (Ours)} & Qwen2-1.5B & \cellcolor{ranktwo}52.2 & \cellcolor{ranktwo}67.6 & \cellcolor{rankone}42.7 & \cellcolor{ranktwo}66.5 & \cellcolor{rankone}70.1 & \cellcolor{rankone}58.2 & \cellcolor{rankone}49.1 & 32.0 & 31.6 \\
\bottomrule
\end{tabular}%
}
\caption{Results on VSI-Bench~\cite{yang2025thinkingspace}. Numerical-answer subtasks are scored with mean relative accuracy and multiple-choice subtasks with accuracy. Baseline scores are compiled from Cambrian-P~\cite{yang2026cambrianp} and GeoThinker-F~\cite{li2026geothinkerf}; ``--'' marks subtask scores that are not reported. Highlighting is applied within the below-7B group, including GeoCompass; the 7B-and-above group is listed for reference. $^\ddagger$ denotes G$^2$VLM-2B finetuned by ourselves on VSI-590K~\cite{yang2026cambrians}.}
\label{tab:vsi}
\end{table}

\begin{table}[!htbp]
\centering
\small
\setlength{\tabcolsep}{2.5pt}
\renewcommand{\arraystretch}{0.80}
\setlength{\aboverulesep}{1pt}
\setlength{\belowrulesep}{1.5pt}
\resizebox{\textwidth}{!}{%
\begin{tabular}{l|c|c|cccc|ccc}
\toprule
\multirow{2}{*}{Method} & \multirow{2}{*}{Frames} & \multirow{2}{*}{Avg.} & \multicolumn{4}{c|}{Numerical Answer (MRA)} & \multicolumn{3}{c}{Multiple-Choice Answer (Acc.)} \\
\cmidrule(lr){4-7} \cmidrule(lr){8-10}
& & & Obj. Count & Abs. Dist. & Obj. Size & Room Size & Rel. Dist. & Rel. Dir. & Route Plan \\
\midrule
\multicolumn{10}{l}{\textit{Baselines}} \\
Chance Level (Random) & ALL & -- & -- & -- & -- & -- & 23.7 & 26.8 & 26.0 \\
Chance Level (Frequency) & ALL & 31.4 & 52.2 & 40.1 & 17.4 & 20.9 & 25.8 & 31.9 & 30.2 \\
\midrule
\multicolumn{10}{l}{\textit{7B and above}} \\
InternVL3.5-8B$^\dagger$~\cite{wang2025internvl35} & 64 & 47.9 & 43.3 & 54.6 & 64.2 & 47.6 & 45.0 & 36.3 & 44.4 \\
Qwen2.5-VL-7B~\cite{bai2025qwen25vl} & 64 & 34.6 & 34.5 & 20.1 & 46.9 & 39.5 & 32.2 & 33.8 & 35.2 \\
VLM-3R-7B$^\dagger$~\cite{fan2025vlm3r} & 32 & 50.1 & 41.6 & 61.6 & 64.8 & 52.5 & 46.5 & 49.5 & 34.1 \\
Cambrian-P-7B$^\S$~\cite{yang2026cambrianp} & 128 & 52.0 & 41.4 & 68.3 & 66.7 & 45.9 & 40.2 & 48.7 & 53.1 \\
\midrule
\multicolumn{10}{l}{\textit{Below 7B}} \\
InternVL3.5-2B~\cite{wang2025internvl35} & 32 & 38.6 & \cellcolor{ranktwo}40.6 & 26.9 & \cellcolor{ranktwo}55.9 & 31.6 & 31.8 & \cellcolor{rankthree}36.8 & \cellcolor{rankone}46.5 \\
Qwen3-VL-2B-Instruct~\cite{bai2025qwen3vl} & 32 & \cellcolor{ranktwo}44.1 & \cellcolor{rankthree}34.7 & \cellcolor{rankthree}45.0 & \cellcolor{rankone}64.8 & \cellcolor{rankthree}45.5 & \cellcolor{ranktwo}43.1 & 32.5 & 43.0 \\
Qwen3.5-2B~\cite{qwen35} & 32 & 34.3 & 33.6 & 32.9 & 41.2 & 14.8 & \cellcolor{rankthree}39.1 & 34.4 & \cellcolor{rankthree}43.8 \\
GeoThinker-3B~\cite{li2026geothinker} & 32 & \cellcolor{rankthree}43.6 & 30.4 & \cellcolor{ranktwo}47.3 & \cellcolor{rankthree}55.5 & 42.2 & \cellcolor{rankone}47.0 & \cellcolor{ranktwo}38.7 & \cellcolor{ranktwo}44.2 \\
G$^2$VLM-2B$^\ddagger$~\cite{hu2025g2vlm} & 32 & 30.7 & 26.9 & 21.9 & 28.4 & \cellcolor{ranktwo}50.9 & 25.4 & 35.4 & 26.4 \\

\midrule
\textbf{GeoCompass (Ours)} & 32 & \cellcolor{rankone}47.4 & \cellcolor{rankone}54.1 & \cellcolor{rankone}53.3 & 45.9 & \cellcolor{rankone}61.6 & 38.0 & \cellcolor{rankone}39.8 & 39.2 \\
\bottomrule
\end{tabular}%
}
\captionsetup{skip=3pt}
\caption{Results on RE-VSI~\cite{zhang2026revsi}. The second column gives the number of input frames. Highlighting is applied within the below-7B group, including GeoCompass; the 7B-and-above group is listed for reference. $^\dagger$ and $^\S$ mark results reported by RE-VSI~\cite{zhang2026revsi} and GeoThinker-F~\cite{li2026geothinkerf}, respectively. $^\ddagger$ denotes G$^2$VLM-2B finetuned by ourselves on VSI-590K~\cite{yang2026cambrians}. MRA denotes mean relative accuracy.}
\label{tab:revsi}
\end{table}
\label{sec:exp-spatial}

Across all benchmarks, GeoCompass shows a clear improvement over G$^2$VLM, which shares its language model.
For a controlled comparison, we finetune G$^2$VLM-2B on the same VSI-590K data~\cite{yang2026cambrians} with the CE loss only ($^\ddagger$ in Tables~\ref{tab:vsi} and~\ref{tab:revsi}).
With the same question-answering data, GeoCompass improves on every subtask, raising the average by 14.8 points on VSI-Bench and 16.7 points on RE-VSI, without camera input at inference.
It also improves substantially over G$^2$VLM on MMSI-Bench and MindCube (Table~\ref{tab:mmsi_mindcube}).

Comparing with models below 7B, GeoCompass achieves the best average on RE-VSI and the second best on VSI-Bench, with the clearest advantages on metric and viewpoint-dependent tasks such as absolute distance, room size, and relative direction.
On RE-VSI, its gains over the next best model in this group reach 13.5 points on object counting and 10.7 points on room size.
It is weaker on route planning and appearance order, which depend more on multi-step planning and temporal order than on camera geometry.
Against larger models, GeoCompass achieves the best MindCube average, outperforms the 7B models on MMSI-Bench, and is only 0.7 points below InternVL2.5-8B, a model four times its size.
It also outperforms Qwen2.5-VL-7B on VSI-Bench and RE-VSI and is comparable to 8B general models on RE-VSI, while 7B spatial expert models remain ahead on the two video reasoning benchmarks.

\begin{table}[!htbp]
\centering
\small
\setlength{\tabcolsep}{2pt}
\renewcommand{\arraystretch}{0.95}
\scalebox{0.9}{%
\begin{tabular}{lc!{\hspace{2pt}}|c|cccc}
\toprule
\multirow{2}{*}{\textbf{Model}} & \multirow{2}{*}{\textbf{Size}} & \multirow{2}{*}{\textbf{MMSI-Bench}} & \multicolumn{4}{c}{\textbf{MindCube}} \\
\cmidrule(lr){4-7}
& & & Avg. & Rotation & Among & Around \\
\midrule
InternVL2.5~\cite{chen2024expanding} & 8B & \cellcolor{rankone}28.00 & 18.68 & \cellcolor{rankthree}36.45 & 18.20 & 13.11 \\
Qwen2.5-VL~\cite{bai2025qwen25vl} & 7B & \cellcolor{rankthree}26.80 & \cellcolor{rankthree}29.26 & \cellcolor{rankone}38.76 & \cellcolor{rankthree}29.50 & \cellcolor{ranktwo}21.35 \\
Spatial-MLLM~\cite{wu2025spatialmllm} & 7B & 26.10 & \cellcolor{ranktwo}32.06 & \cellcolor{ranktwo}38.39 & \cellcolor{ranktwo}32.82 & \cellcolor{rankthree}20.92 \\
G$^2$VLM~\cite{hu2025g2vlm} & 2B & 6.20 & 17.43 & 8.50 & 23.17 & 10.80 \\
\midrule
\textbf{GeoCompass (Ours)} & 2B & \cellcolor{ranktwo}27.30 & \cellcolor{rankone}34.29 & 33.00 & \cellcolor{rankone}36.00 & \cellcolor{rankone}31.20 \\
\bottomrule
\end{tabular}%
}
\caption{Accuracy (\%) on MMSI-Bench~\cite{yang2025mmsibench} and MindCube~\cite{yin2025mindcube}. MindCube results for InternVL2.5, Qwen2.5-VL, and Spatial-MLLM follow G$^2$VLM~\cite{hu2025g2vlm}; the Among and Around scores of Spatial-MLLM are exchanged relative to that table so that they are consistent with its reported average.}
\label{tab:mmsi_mindcube}
\end{table}

\paragraph{On-device benchmark.}
Finally, Table~\ref{tab:edge_benchmark} reports results on 80 scenes from our on-device benchmark, GeoCompass-Data (\S\ref{sec:benchmark}).
GeoCompass and the compared models all achieve modest performance, highlighting substantial room for improvement in understanding these scenes.
With native support for camera geometry as an explicit input modality, GeoCompass achieves better overall performance when camera poses are provided, demonstrating the benefit of directly grounding spatial reasoning in viewing geometry.

\begin{table}[!htbp]
\centering
\scriptsize
\setlength{\tabcolsep}{2pt}
\renewcommand{\arraystretch}{0.95}
\resizebox{0.85\linewidth}{!}{%
\begin{tabular}{l|c|ccc|cc}
\toprule
\multirow{2}{*}{Model} & \multirow{2}{*}{Avg.}
& \multicolumn{3}{c|}{Configurational Reasoning}
& \multicolumn{2}{c}{Metric Measurement} \\
\cmidrule(lr){3-5} \cmidrule(lr){6-7}
& & Obj. Count & Rel. Dist. & Rel. Dir. & Obj. Size & Abs. Dist. \\
\midrule
GeoThinker-3B~\cite{li2026geothinker} & 33.54 & 24.82 & 25.00 & 57.14 & 30.38 & 30.36 \\
InternVL3.5-2B~\cite{wang2025internvl35} & 34.95 & 29.92 & 33.33 & 57.14 & 17.92 & 36.43 \\
\textbf{GeoCompass (w/o camera)} & 27.88 & 8.22 & 29.17 & 39.29 & 37.36 & 25.36 \\
\textbf{GeoCompass (w/ camera)} & 32.02 & 10.11 & 27.08 & 53.57 & 41.13 & 28.22 \\
\bottomrule
\end{tabular}%
}
\caption{Evaluation on our on-device scene understanding benchmark. The RGB-only GeoCompass variant uses 16 frames; the other receives camera poses at inference. Object counting, relative distance, and relative direction use accuracy; object size and absolute distance use mean relative accuracy.}
\label{tab:edge_benchmark}
\end{table}

\subsection{Ablation Study}
\label{sec:exp-ablation}

We ablate the joint training used in the question-answering stage.
Table~\ref{tab:ablation_training_mode} compares finetuning with the language cross-entropy (CE) loss alone, without camera input or geometry supervision, against the joint VG+CE objective on the same data.
VG+CE improves all subtasks on VSI-Bench, with the largest gains on metric tasks such as object size, relative distance, and room size.
Since both models are evaluated without camera input, the gain comes from camera-aware training rather than from additional input at inference.

\begin{table}[!htbp]
\centering
\small
\setlength{\tabcolsep}{2pt}
\renewcommand{\arraystretch}{0.95}
\resizebox{0.85\linewidth}{!}{%
\begin{tabular}{l|c|cccc|cccc}
\toprule
\multirow{2}{*}{Training mode} & \multirow{2}{*}{Avg.}
& \multicolumn{4}{c|}{Numerical Answer}
& \multicolumn{4}{c}{Multiple-Choice Answer} \\
\cmidrule(lr){3-6} \cmidrule(lr){7-10}
& & Count & Abs. Dist. & Size & Room
& Rel. Dist. & Rel. Dir. & Route & Order \\
\midrule
CE only & 43.60 & 65.38 & 36.67 & 46.52 & 58.16 & 41.83 & 46.66 & 28.35 & 25.24 \\
\rowcolor{black!10} VG + CE & 52.20 & 67.58 & 42.67 & 66.50 & 70.10 & 58.17 & 49.08 & 31.96 & 31.55 \\
\bottomrule
\end{tabular}%
}
\caption{Ablation of the training objective on VSI-Bench. VG denotes the visual geometry loss and CE the language cross-entropy loss. The CE-only model is trained without camera input.}
\label{tab:ablation_training_mode}
\end{table}

\FloatBarrier
\section{Conclusion}
\label{sec:conclusion}
We present GeoCompass, a camera-aware vision-language model that connects viewing geometry with 3D scene reconstruction and spatial reasoning.
Camera parameters serve as both an input modality and a prediction target within a unified dual-expert architecture.
Trained in this way on a limited set of geometry data, GeoCompass matches or improves on G$^2$VLM in indoor camera pose, depth, and point map estimation, and, with the same question-answering data, improves its average score by 14.8 points on VSI-Bench and 16.7 points on RE-VSI, all from RGB input alone.
We also introduce an on-device benchmark built on edge-device captures and real-time inferred camera poses.
Providing camera poses further improves performance on the on-device benchmark.
GeoCompass remains weaker outdoors and less precise than dedicated reconstruction models at tight pose thresholds; future work will extend training to outdoor scenes to improve robustness across viewing conditions and scene layouts.

\phantomsection
\addcontentsline{toc}{section}{References}
\bibliographystyle{ieeenat_fullname}
\bibliography{references}

\end{document}